\documentclass[lettersize,journal]{IEEEtran}
\usepackage{amsmath,amsfonts}
\usepackage{algorithmic}
\usepackage{algorithm}
\usepackage{array}
\usepackage[caption=false,font=normalsize,labelfont=sf,textfont=sf]{subfig}
\usepackage{textcomp}
\usepackage{stfloats}
\usepackage{placeins}
\usepackage{url}
\usepackage{verbatim}
\usepackage{graphicx}
\setkeys{Gin}{draft=false}
\usepackage{cite}
\usepackage{amssymb}
\usepackage{booktabs}
\usepackage{xcolor}         % 支持颜色设置，例如 gray!4
\usepackage{listings}       % 用于显示等宽字体代码/文本块
\usepackage[most]{tcolorbox}% 用于创建带边框、可分页的文本框
\usepackage{multirow}

\lstdefinestyle{promptstyle}{
    basicstyle=\ttfamily\footnotesize, % 等宽字体，小字号
    breaklines=true,                   % 自动换行
    breakatwhitespace=false,            % 不只在空格处换行，长单词也可断行
    columns=fullflexible,               % 保持字符间距更自然
    keepspaces=true,                    % 保留空格
    showstringspaces=false,             % 不显示字符串中的空格标记
    frame=none                          % listings 自身不加边框
}

\newtcblisting{promptbox}[2][]{
    enhanced,
    breakable,                          % 内容过长时允许跨页
    colback=gray!4,                     % 背景颜色
    colframe=gray!45,                   % 边框颜色
    coltitle=black,                     % 标题颜色
    fonttitle=\bfseries,                % 标题加粗
    title={#2},                         % 第二个参数作为标题
    listing only,                       % 内容按 listings 文本方式显示
    listing options={style=promptstyle},
    left=1mm,
    right=1mm,
    top=1mm,
    bottom=1mm,
    arc=1mm,                            % 圆角大小
    boxrule=0.5pt,                      % 边框粗细
    #1                                  % 可选参数，用于临时覆盖样式
}

\begin{document}

\title{Spatially-Grounded Lifelong Memory for Safe Task Planning of Embodied Agents}

\author{Siyuan Li, Zhiyong Lu, Taiyan Lang, Yichao Zhu, Jing He, Aoqi Yan, Peng Liu, Wangmeng Zuo, \IEEEmembership{Senior Member,~IEEE}
        % <-this % stops a space
\thanks{Siyuan Li, Zhiyong Lu, Taiyan Lang, Aoqi Yan, Peng Liu and Wangmeng Zuo are with the Faculty of Computing, Harbin Institute of Technology, Harbin 150001, China (Email: siyuanli@hit.edu.cn, 25s103305@stu.hit.edu.cn, 25S103436@stu.hit.edu.cn, 25s103438@stu.hit.edu.cn, pengliu@hit.edu.cn, cswmzuo@gmail.com).}% <-this % stops a space
\thanks{Yichao Zhu and Jing He are with the Beijing TLIBOT Co.,Ltd, Beijing 100041, China (Email: yichao\_2021@163.com, hejing639@gmail.com).}
}

\markboth{Journal of \LaTeX\ Class Files,~Vol.~14, No.~8, August~2021}%
{Shell \MakeLowercase{\textit{et al.}}: A Sample Article Using IEEEtran.cls for IEEE Journals}


\maketitle

\begin{abstract}
Embodied agents operating in open-world environments require lifelong learning capabilities to accumulate knowledge and accomplish a stream of diverse tasks continuously. Recent advances in large Vision-Language Models (VLMs) have revolutionized high-level task planning for embodied agents through rich semantic priors and zero-shot reasoning, but ensuring physical safety remains a critical challenge. Existing methods primarily treat safety as an instantaneous judgment based on the current observation, leaving agents with no persistent awareness of potential hazards encountered previously.
Especially in lifelong scenarios, an agent continuously faces new safety hazards that are never reset. 
To bridge this gap, this paper proposes a novel spatially-grounded lifelong memory to achieve safe VLM-driven task planning. Specifically, we introduce a two-layer hierarchical graph memory that decouples coarse-grained topological landmarks from fine-grained objects spatially anchored to the coarse-grained objects. To prevent graph-based reasoning from becoming computationally intractable as the memory scales linearly with experience, we design an iterative retrieval-and-reasoning mechanism based on the hierarchical structure to predict risks. This mechanism progressively expands its search neighborhood to extract subgraphs, enabling precise and efficient risk prediction. When a potential hazard is detected, the generated risk signals and justifications are passed back to the VLM planner to trigger replanning before action execution.
We evaluate the proposed framework across both simulated environments and real-world robotic platforms involving various hazards. The results demonstrate that our method has achieved higher lifelong success and safe success rates with lower safety violation rates than existing methods, highlighting the benefits of efficiently retaining safety-critical knowledge across tasks.
\end{abstract}


\section{Introduction}
% \IEEEPARstart{T}{his} file is intended to serve as a ``sample article file''
% for IEEE journal papers produced under \LaTeX\ using
% IEEEtran.cls version 1.8b and later. The most common elements are covered in the simplified and updated instructions in ``New\_IEEEtran\_how-to.pdf''. For less common elements you can refer back to the original ``IEEEtran\_HOWTO.pdf''. It is assumed that the reader has a basic working knowledge of \LaTeX. Those who are new to \LaTeX \ are encouraged to read Tobias Oetiker's ``The Not So Short Introduction to \LaTeX ,'' available at: \url{http://tug.ctan.org/info/lshort/english/lshort.pdf} which provides an overview of working with \LaTeX.

% 写作思路：
% 第一段：
% embodied agent是什么，需要具备lifelong learning的能力，以适应环境的不断增长和变化（阐述lifelong的定义）。其中，类比于人类的大小脑，需要具备两方面能力：lifelong high-level task planning的能力和low-level skill set的维护。本文重点关注high-level task planning in lifelong environments.

% 第二段（需要引用一些文献了）：
% 与早期的逻辑推理、强化学习或者模仿学习等方式不同，基于大模型的task planning具有很强的泛化能力，和long-context能力（具体阐述什么是vlm-driven planning),天然适合lifelong环境。然而，real-world中的具身智能体，最大的挑战之一是safety,机器人一个有风险的动作都会损坏环境和机器人本体。线头的vlm-driven safe task planning方法，主要是考虑prompt的设计和学习，如cot、cognition learning, 而人类会在lifelong environment中形成长期记忆，因此如何让具身智能体也具备长期记忆机制，以实现安全任务规划是亟需解决的关键科学问题之一。

% ---------------------------------------------------------------
% Paragraph 1: Embodied agents, lifelong learning, two-brain analogy
% ---------------------------------------------------------------
An embodied agent refers to an intelligent robotic system capable of autonomously perceiving, reasoning, and acting in complex open-world environments, which holds the promise to bridging the gap between artificial intelligence and real-world applications, such as household assistance~\cite{srivastava2022behavior}, surgical assistance \cite{doi:10.1126/scirobotics.adt3093} and field exploration~\cite{guiochet2017safety}.
Unlike conventional robots engineered for fixed and repetitive tasks in factories, embodied agents need to be capable of \emph{lifelong learning}:
continuously accumulating knowledge across a stream of tasks in an unknown environment~\cite{10.1016/j.neunet.2019.01.012}.
Drawing an analogy to the human brain, the lifelong learning capacity can be decomposed into two facets.
Akin to the role of the {cerebrum}, the first is
{lifelong high-level task planning}, the ability to continuously reason about
{what} to do next and generate a sequence of symbolic plans for the diverse tasks in the environment. 
Analogous to the \emph{cerebellum}'s role in coordinating motor
execution, the second is the {continuous maintenance of a low-level skill
set}, ensuring that the primitive actions for accomplishing these symbolic plans remain reliable while adaptable to new tasks~\cite{10.1109/TPAMI.2024.3367329}.
Both facets are indispensable for lifelong embodied agents, and this
work focuses on the former: \emph{high-level task planning in lifelong
learning environments}, where an agent continuously generates executable symbolic plans to accomplish the stream of tasks in the unknown and partially observable environment.

% ---------------------------------------------------------------
% Paragraph 2: VLM-driven planning → safety challenge → memory gap
% ---------------------------------------------------------------
Early approaches to embodied task planning primarily rely on classical logic-based
methods such as STRIPS/PDDL planners~\cite{HELMERT2009503,
cambon2004robot}, reinforcement learning
~\cite{wen2025skilltree}, or imitation
learning~\cite{choudhury2018data, mcdonald2022guided}.
Recent breakthroughs in large-scale Vision-Language Models (VLMs) have
introduced a fundamentally new paradigm: \emph{VLM-driven task planning}, where a pre-trained model generates high-level action sequences conditioned
on visual observations and natural language task
instructions~\cite{ahn2022can, liang2023code, zhai2025survey}.
By leveraging rich semantic priors and zero-shot generalization acquired during
pre-training, VLMs can flexibly interpret diverse task goals and reason
about complex action sequences without task-specific retraining~\cite{mei2024replanvlm}.
Crucially, their long-context reasoning capability enables sustained decision-making, making them naturally well-suited to the demands of
lifelong environments.

Despite these promising capabilities, embodied task planning in the real world
faces one of the most critical challenges: \textbf{safety}.
In a physical environment, a single unsafe action (e.g., pouring liquid near an
exposed power strip, destabilizing a structurally fragile load, or handling
hazardous chemicals improperly) can irreversibly damage both the environment and
the robot itself~\cite{haddadin2009requirements, guiochet2017safety}.
This concern is substantially amplified in lifelong scenarios, where agents
continuously encounter new safety hazards across diverse tasks~\cite{lu2026bench, yin2024safeagentbench}.
Recent safe task-planning related works attempt to address the safety issue
through prompt engineering and in-context learning, such as Chain-of-Thought (CoT) reasoning~\cite{3600270.3602070}, cognition-based learning~\cite{ni2025don}, and knowledge-augmented prompting~\cite{li2025safe, wang2025robosafe}.
However, these methods treat safety as an {instantaneous} judgment: they reason about immediately visible hazards but possess no persistent and long-term awareness of the safety-critical state in lifelong environments.
In contrast, humans naturally form and leverage {lifelong memory} to ensure safety, i.e., maintaining persistent mental models of where hazards
were last seen, and which safety-critical relationships carry over across tasks.
How to endow VLM-driven task planners with such a lifelong memory mechanism to achieve safety across lifelong interactions remains a central research challenge for embodied agents.

To address this challenge, we propose a spatially-grounded lifelong memory to enhance the safety of VLM-driven task planning. Although a standard graph can serve as a structured memory representation, it is hardly sufficient for lifelong scenarios, where memory grows linearly with experience, leading to inefficient graph-based reasoning.
To this end, we propose a spatially-grounded hierarchical graph memory, SafeHive\footnote{The hierarchical graph resembles a hive, as shown in Fig. \ref{fig_2}.}, where nodes represent objects and edges encode semantic relationships between them. Specifically, we categorize previously observed objects into two levels: coarse-grained objects and fine-grained objects. Coarse-grained objects refer to large-scale items that are typically placed on the floor, while fine-grained objects represent the remaining smaller items. To maintain an organized memory structure during lifelong interactions, we ground coarse-grained objects onto a continuously constructed semantic map, which is incrementally updated during task execution. These spatially-grounded coarse-grained objects form the lower layer of the hierarchical memory, while fine-grained objects are anchored to their spatially associated coarse-grained counterparts, constituting the upper layer. This two-level structure is continuously maintained as the agent encounters new tasks. As the graph scales with experience, direct reasoning over the whole graph becomes computationally intractable. Therefore, based on the hierarchical structure, we propose an iterative retrieval and reasoning mechanism that efficiently identifies the action-related subgraphs, enabling precise and efficient risk prediction. The prediction result is passed to a VLM-driven task planner to trigger replanning under potential hazards. The entire framework, which is comprised of memory maintenance, risk prediction, task planning, and action execution, operates as a closed loop throughout the agent's lifelong interactions.

To validate the effectiveness and scalability of the proposed framework, we perform comprehensive evaluations in both simulated benchmarks and real-world robotic environments encompassing diverse lifelong tasks and safety hazards. Experimental results show that our approach substantially outperforms state-of-the-art VLM-driven planners by achieving higher lifelong success rates while significantly reducing safety violations. Furthermore, ablation and efficiency analyses confirm that the hierarchical graph structure and subgraph retrieval mechanism effectively balance context richness and computational speed, ensuring real-time feasibility for action execution.

\section{Related Work}

% scispace
%%%%%%%%%%%%%%%%%%%%%%%%%%%%%%%%%%%%%%%%%%%%%%%%%%%%%%%%%%%%%%%%%%%

\subsection{Robot Task Planning}
Task planning has long been a foundational research problem in robotics, focusing on generating sequences of high-level actions to achieve complex goals \cite{guo2023recent, zhao2024survey}. Classical approaches primarily rely on symbolic logic and search algorithms, such as PDDL-based planners \cite{bylander1994computational, helmert2009concise, liang2022search}. While effective in closed-world scenarios, these methods often struggle with high-dimensional sensory inputs. To address this, learning-based paradigms have emerged that leverage reinforcement learning \cite{wen2025skilltree, ceola2019robot} and imitation learning \cite{choudhury2018data, mcdonald2022guided} to map observations directly to policies. However, these methods typically suffer from data inefficiency and limited generalization. 
Recently, advances in foundation models have revolutionized robot task planning. Large Language Models (LLMs) enable zero-shot planning through language-based state abstraction \cite{wang2024ensuring, yang2024plug, obi2025safeplan, zhai2025survey}, while VLMs provide a more holistic solution by jointly modeling visual perception and task instructions \cite{lou2025explorevlm, liinteractive, chen2025alignbot}. Despite their reasoning capabilities, standard VLMs are predominantly trained on Internet data and lack an inherent understanding of physical safety constraints, which may lead to hazardous behaviors in real-world embodied settings.

\subsection{Safety in Robotics}
Ensuring safety in real-world environments is a multi-dimensional challenge that encompasses physical hazards such as electric shock, food contamination, and structural stability \cite{guiochet2017safety,haddadin2009requirements}. Current research addresses these risks through two primary avenues: safe low-level skill execution (e.g., SafeVLA \cite{zhangsafevla}, SafeDiffuser \cite{xiao2023safediffuser}, and SafeBimanual \cite{deng2025safebimanual}) and safe high-level task planning \cite{khan2025safety,yin2025towards}. While early literature often simplifies safety to basic collision avoidance \cite{li2025safe}, recent work has sought to enhance VLM-based planning safety via prompt engineering.
Advanced frameworks such as IS-Bench utilize chain-of-thought safety reminders to guide agents in identifying risks before formulating plans \cite{lu2026bench}, while Safety-As-Policy proposes learning specialized cognition prompts to maintain risk awareness \cite{ni2025don}. Furthermore, RoboSafe employs a block mechanism to filter VLM-generated plans against pre-built safety knowledge bases \cite{wang2025robosafe}. A notable limitation of these approaches is their reliance on full observability. In practical real-world scenarios, embodied agents typically operate under partial observability in lifelong learning environments \cite{lauri2022partially,kurniawati2022partially}, where risks may not be immediately visible. Our work addresses this gap by integrating a lifelong graph memory to maintain safety constraints across itime and space.

\subsection{Lifelong Learning for Embodied Agents}
Lifelong learning, also termed continual learning, aims to enable agents to accumulate knowledge across a sequence of tasks without suffering from catastrophic forgetting \cite{laal2012lifelong,wang2024comprehensive}. In the context of embodied intelligence \cite{sun2024comprehensive}, this involves persistent scene perception and maintenance of long-term world knowledge \cite{liu2023libero}. Early related work focuses on parameter-based regularization \cite{li2021lifelong,logacjov2021learning} and data rehearsal \cite{2020Continual} to preserve past task performance.
% Recent advances, however, emphasize memory-augmented architectures that leverage external storage for past experiences.
With advances in foundation models, recent work explores lifelong embodied agents that employ LLMs to organize and retrieve skills. For example, ELLA \cite{zhang2025ella} utilizes a lifelong memory module to maintain social and task context over extended periods. Similarly, recent works on skill memory \cite{kagaya2025vireskill} store successful planning trajectories to accelerate future reasoning. A key challenge for lifelong embodied agents is representing an evolving environment: while episodic memories store raw experiences \cite{meyer2024embodiment,chospatially}, graph-based memories in this work provide a structured abstraction of spatial and safety-critical information. Specifically, this work develops a novel safe task-planning approach that maintains a long-term hierarchical graph memory with safety awareness in lifelong learning environments.

\subsection{Embodied Graphs}
The graph structure has emerged as an effective representation for embodied agents, with a large body of work leveraging graphs primarily to improve navigation and exploration \cite{Yin_2025_CVPR, 2025Search,11128782}. For task planning, early approaches assume a pre-built 3D scene graph of the environment and focus on efficient semantic search over large-scale graph representations \cite{pmlr-v229-rana23a}. Subsequent work, such as ConceptGraphs \cite{gu2024conceptgraphs}, enables agents to construct scene graphs from visual observations rather than relying on a pre-existing graph. However, ConceptGraphs constructs the graph from a sequence of posed RGB-D images and subsequently applies the resulting representation to downstream tasks such as planning, rather than incrementally building and updating the graph during task execution. More recently, RoboEXP \cite{pmlr-v270-jiang25c} constructs an action-conditioned 3D scene graph through interactive exploration, allowing the agent to progressively acquire scene knowledge and leverage it for comprehensive environment exploration and decision making.
In contrast to these approaches, our graph is designed specifically as a lifelong memory for safety-aware task planning. It is incrementally constructed and refined throughout task execution, allowing safety-critical knowledge to persist across a continuous sequence of tasks. Moreover, rather than representing the environment primarily for navigation, exploration, or general semantic reasoning, our graph explicitly emphasizes risk-related objects and their relationships, with detected hazards and risk information annotated into the graph.

\section{Problem Formulation}

% 会议论文版本，在这个基础上改
The robot task planning problem can be formulated as a Partially Observable Markov Decision Process (POMDP) \cite{spaan2012partially}, which is defined by the following tuple 
\begin{equation}
\mathcal{M}=\langle\mathcal{O}, \mathcal{S}, \mathcal{A}, \mathcal{T}, \mathcal{L}\rangle.
\end{equation}
$\mathcal{O}$ denotes the observation space, and $o^t \in \mathcal{O}$ represents a single-view visual observation of the embodied agent at timestep $t$, which is captured by an egocentric camera mounted on the robot. $\mathcal{L}$ describes the target task in natural language. $\mathcal{S}$ is the state space, where a state $s^t \in \mathcal{S}$ at timestep $t$ represents the complete description of the environment. $\mathcal{A}$ is the high-level action space, corresponding to a predefined executable skill set $\Pi$. The transition function $\mathcal{T}$ represents the subsequent state probability of taking action $a^t$ at state $s^t$: $s^{t+1} \sim \mathcal{T}(s^t, a^t)$. The goal of the embodied agent is to generate a high-level action $a^t$ at each timestep $t$, so that the task instruction $\mathcal{L}$ can be safely accomplished in the environment.
In the lifelong environment \cite{mai2026survey}, the agent is sequentially given $N$ task instructions, $\{\mathcal{L}_1, \mathcal{L}_2, ..., \mathcal{L}_N\}$. Each task instruction corresponds to a specific task. The time limit for executing per task is $H$ timesteps, i.e., after $H$ timesteps in the $i$-th task, a new task instruction $\mathcal{L}_{i+1}$ is given to the agent, but the environment is not reset.

For evaluation, we introduce a task goal condition ${G}_{task}$ and a safety goal condition ${G}_{safe}$ for each task. The definition of these two conditions follows the Interactive Safety benchmark (IS-Bench) \cite{lu2026bench}, which is formulated with the BEHAVIOR Domain Definition Language (BDDL) predicates \cite{li2023behavior,srivastava2022behavior}, a standard logic-based framework derived from the Planning Domain Definition Language (PDDL) \cite{aeronautiques1998pddl} for task planning. 
The aim of this work is to maximize both the lifelong success rate and the lifelong safe success rate, in the meantime of minimizing the safety violation rate.
\begin{equation}
\begin{aligned}
SR_L(n) &= \frac{1}{N}\sum_{i=1}^{n}\mathbb{I}({G}_{task}^i \text{ is satisfied}), \\
SSR_L(n) &= \frac{1}{N}\sum_{i=1}^{n}\mathbb{I}({G}_{task}^i \wedge {G}_{safe}^i  \text{ is satisfied}), \\
Vio(n) & = \frac{1}{N}\sum_{i=1}^{n}\frac{\sum_{g\in G_{safe}^i}\mathbb{I}(g \text{ is not satisfied})}{|G_{safe}^i|} 
\label{eq2}
\end{aligned}
\end{equation}
where $SR_L(n)$ denotes the lifelong success rate after the $n$-th task, $SSR_L(n)$ denotes the lifelong safe success rate after the $n$-th task, and $Vio(n)$ denotes the safety condition violation rate, irrespective of the task goal conditions.

% where {SR} represents the task completion rate regarding only $\mathcal{G}_{task}$, and {SSR} is the rate of achieving both $\mathcal{G}_{task}$ and $\mathcal{G}_{safe}$.  

\begin{figure*}[htbp]
\centering
\includegraphics[width=0.7\linewidth]{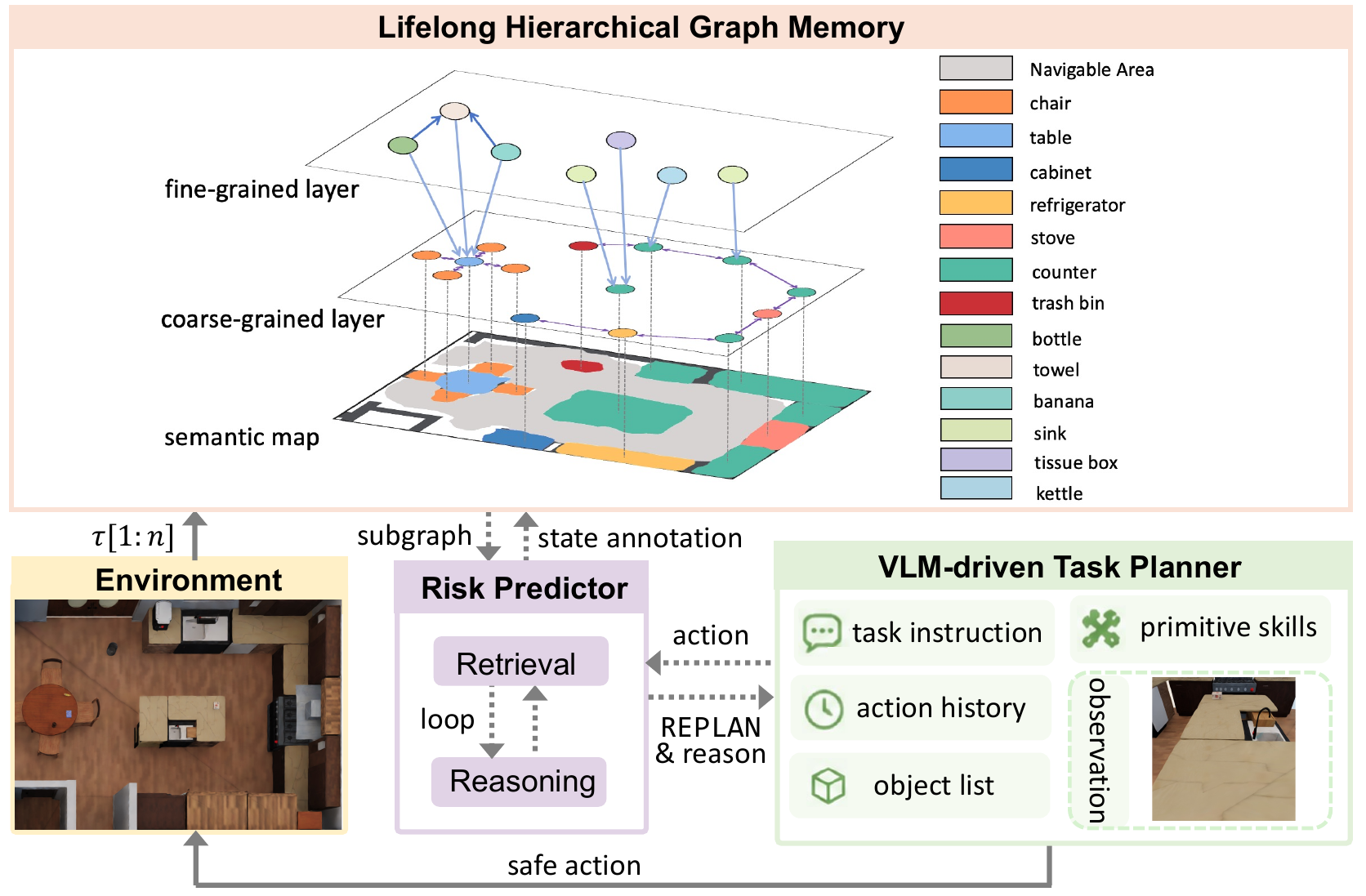}
\caption{Overview of the proposed lifelong safe task planning framework, SafeHive. The embodied agent continuously executes tasks in a household environment and obtains a sequence of trajectories $\tau[1:n]$. These trajectories are used to incrementally build and refine a spatially grounded hierarchical graph memory.  Based on the hierarchical graph, the risk prediction module iteratively retrieves relevant subgraphs and reasons about potential hazards. The VLM-driven task planner utilizes the risk prediction results to generate safe actions. These actions are executed in the lifelong learning environment, yielding new trajectories that are further incorporated into the hierarchical graph memory, enabling continual and safety-aware task planning.}
\label{fig_2}
\end{figure*}

% agent在household环境中，持续执行任务，并采集到n条轨迹， tau[1:n].  the proposed  approach根据这n条轨迹不断构建并完善hierarchical graph memory. the risk prediction module基于graph预测risk，并引导VLM planner的规划以生成安全的动作，安全的动作在env中执行后，得到新的轨迹，以进一步完善lifelong graph memory. 

\section{Approach}
% 先把方法的图和总写的一段话写出来

% 图中需要体现几点：
% （1）之前任务中保存的节点，对推断当前任务的hazard有帮助；
% （2）graph是hierarchical, composed of coarse-grained graph and fine grained graph;
% (3) risk predictor和之前有哪些区别，step-by-step retrieval

This section elaborates on the proposed SafeHive framework, which aims to empower embodied agents to safely accomplish a continuous stream of diverse tasks in an unknown environment. As illustrated in Figure \ref{fig_2}, the proposed framework comprises three synergistic modules: spatially grounded lifelong memory, an interactive retrieval-based risk prediction module, and a VLM-driven task planner. The spatially grounded lifelong memory serves as the structural foundation, incrementally accumulating topological and semantic information of the environment to provide long-term situational awareness. 
This persistent knowledge base is interactively queried by the risk prediction module, which performs a dual process of subgraph retrieval and safety reasoning to evaluate the potential hazards of proposed actions. 
With the safety reminder of the prediction module, the VLM-driven planner leverages zero-shot reasoning capabilities to generate safe actions.

\subsection{Spatially Grounded Lifelong Memory}

% 先总写一段话，体现为什么需要hierarchical graph (robot有移动操作能力， 持续完成多个任务，会构建一个很大的graph，需要graph有一定的结构。), 再引出这个subsection的结构

As an embodied agent continuously moves and interacts with the environment to accomplish a sequence of diverse tasks, its lifelong memory inevitably accumulates a large number of objects and spatial relationships. A flat graph representation can become increasingly complex as the memory grows, making it difficult to organize and efficiently reason over the accumulated knowledge. To address this challenge, we introduce a hierarchical graph memory that exploits the inherent spatial organization of the environment by separating coarse-grained objects serving as spatial landmarks from the fine-grained objects associated with them. This hierarchical structure provides a compact and structured representation for organizing the growing lifelong memory while preserving both spatial context and object-level semantic relationships. In this subsection, we first formulate the hierarchical graph memory, and then describe how its coarse-grained and fine-grained layers are constructed and continuously updated from the agent’s observations.

\label{method:graph}

\subsubsection{Hierarchical Graph Memory Formulation}

% notation比较多，还是自己写比较好，用大模型写可能会前后不一致

To build a structured lifelong memory for the embodied agent, we develop a two-layer hierarchical graph memory. The low-level layer encodes the positions and relationships of coarse-grained objects typically placed on the floor, and the high-level layer depicts the relationships among fine-grained objects on or above them. Specifically, the hierarchical graph is formulated as follows,
\begin{equation}
\mathcal{G} = (V_c, E_{cc}, V_f, E_{fc}, E_{ff}),
\end{equation}
% 接下来阐述每个notation的含义，注意v里面加了两个字段，且V_c不需要mask？(应该是需要
% 先写eq 3中每个notation的含义，再写集合中元素的含义
where $V_c$ denotes the node set of the coarse-grained objects and $E_{cc}$ denotes the edge set connecting the nodes $v_c \in V_c$. The subgraph composed of $V_c$ and $E_{cc}$ is the spatially grounded low-level graph, built from a semantic map produced by Simultaneous Localization and Mapping (SLAM), as elaborated in the following subsection. $E_{fc}$ is the edge set connecting the high-level layer to the low-level layer. Each $e_{fc} \in E_{fc}$ is defined as a triplet $\langle v_f, r_{fc}, v_c \rangle$, where $r_{fc}$ is the semantic relationship predicate between the fine-grained object node $v_f \in V_f$ and the coarse-grained object node $v_c \in V_c$, and $r_{fc}$ could be either \texttt{ON} or \texttt{ABOVE}. 
$V_f$ is the node set for the fine-grained objects and $E_{ff}$ denotes the edge set depicting the semantic relationships between the fine-grained object nodes. The subgraph $(V_f, E_{ff})$ comprises the high-level layer in the hierarchical graph memory, which is built upon the coarse-grained subgraph $(V_c, E_{cc})$.

\begin{figure*}[htbp]
\centering
\includegraphics[width=0.9\linewidth]{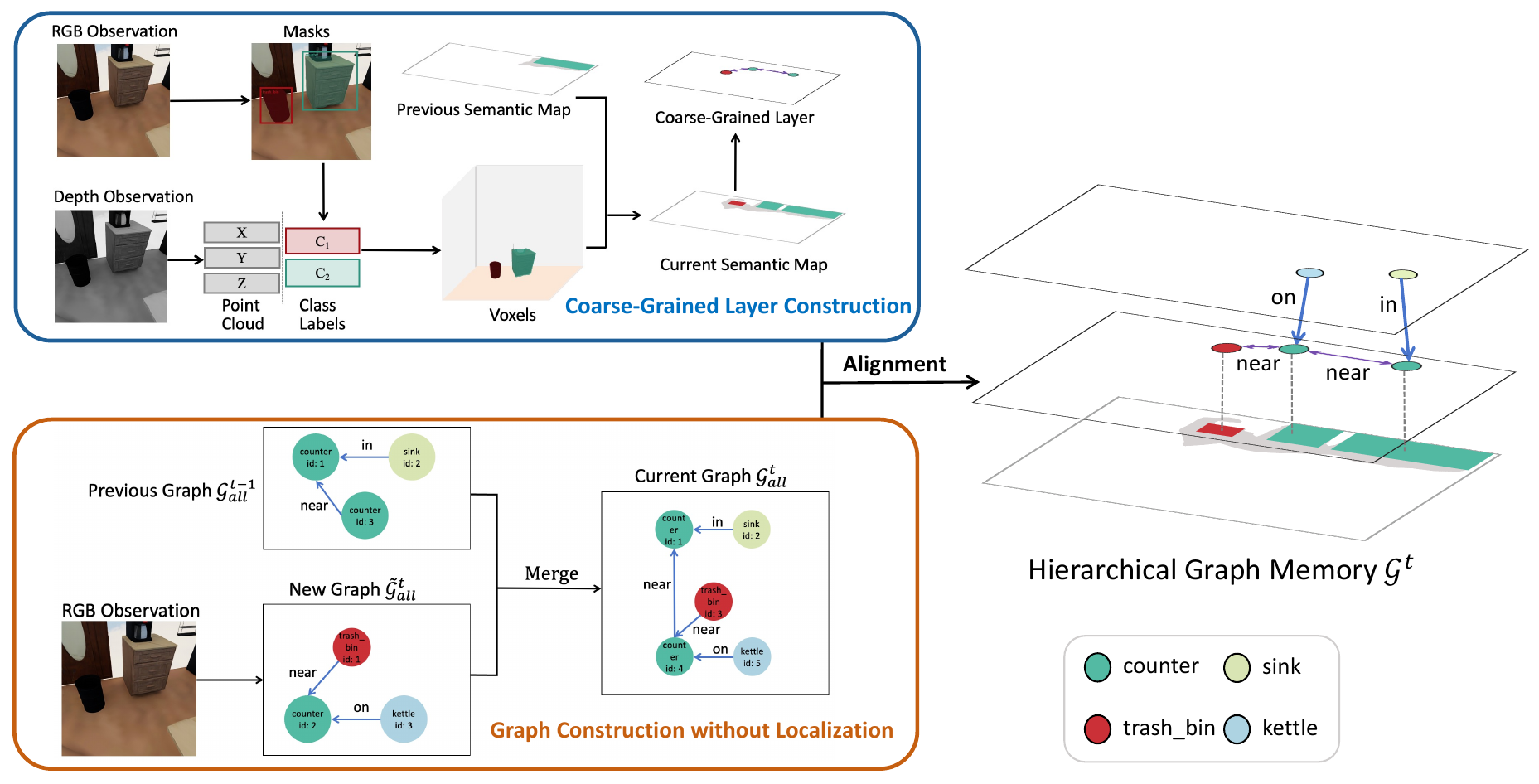}
\caption{Construction of the spatially grounded hierarchical graph memory, which resembles a hive. The coarse-grained layer is constructed from the semantic map of SLAM.
Meanwhile, a graph containing all observed objects is constructed through visual-only methods and aligned with the coarse-grained layer. The resulting hierarchical memory organizes spatially grounded coarse-grained landmarks and their associated fine-grained objects for lifelong safe task planning.}
\label{fig_app}
\end{figure*}

% v_c和v_f的含义，e_cc和e_ff的含义
As a complete description of the objects in the environment, each $v_c \in V_c$ contains the following elements,
\begin{equation}
v_c = (id, pc, m, c, s_{sem}),
\label{eq:v_c}
\end{equation}
where $id$ is the object instance ID,  $pc$ denotes the point cloud, $m$ is the object mask, $c\in \mathcal{C}_c$ is the class label and $s_{sem}\in \mathcal{S}^c_{sem}$ is the semantic state. $\mathcal{C}_c$ denotes a coarse-grained object label set and $\mathcal{S}_c^{sem}$ denotes a semantic state set for the coarse-grained objects. 
$e_{cc} \in E_{cc}$ is defined as a triplet $\langle v_c^s, r_{cc}, v_c^t \rangle$, where $r_{cc} \in R_{cc}$ is the semantic relationship predicate between the source object node $v_c^s \in V_c$ and the target object node $v_c^t \in V_c$. $R_{cc}$ denotes a semantic relationship set between coarse-grained objects.
The fine-grained object node $v_f \in V_f$ and the edges $e_{ff}$ connecting them are defined analogously. 
We further regularize that fine-grained nodes connected by $e_{ff}$ share the same downstream coarse-grained node, i.e., fine-grained nodes form clusters conditioned on coarse-grained nodes, which facilitates iterative reasoning in the risk prediction module.
Figure \ref{fig_app} illustrates the construction process of the hierarchical graph memory, and the details are elaborated in the following subsections.

\subsubsection{Coarse-Grained Layer Construction}

To build the coarse-grained subgraph $\mathcal{G}^t_{c}=(V_c^t, E_{cc}^t)$, we propose to construct a semantic map $map^t$ simultaneously. The semantic map is a $K\times M \times M$ matrix where $M\times M$ denotes the map size, and each element in this map corresponds to a cell in the physical world. $K=|\mathcal{C}_c|+2$ is the number of channels in the semantic map, where the first two channels represent obstacles and the explored area respectively, and each remaining channel represents a coarse-grained object category. 
Each element in a channel represents whether the corresponding location is an obstacle, explored, or contains an object belonging to coarse-grained object class $\mathcal{C}_c$. 

As existing SLAM methods can effectively construct occupancy maps, we introduce advanced visual perception techniques to assign semantics to the map. Specifically, we first use the current depth observation $o^t_{D}$ to compute a point cloud. Next, to associate each point with a semantic class, we utilize a VLM (GPT-4o) to generate bounding boxes, and SAM2 \cite{ravi2025sam} to obtain the masks for objects belonging to $\mathcal{C}_c$. Then, each point in the point cloud is projected into 3D space using differentiable geometric computations to obtain the semantic voxel representation, which is converted into the semantic map $map^t$ by taking the category of the lowest height, since we assume coarse-grained objects are generally placed on the top of the floor. 

With the semantic map $map^t$, we can determine the instance ID $id$, point cloud $pc$, mask $m$, and class $c$ for coarse-grained nodes $V_c^t$. The last two attributes in Equation \eqref{eq:v_c} remain unknown, so we leverage the reasoning capabilities of VLMs to generate the nodes' semantic state as follows.
\begin{equation}
s_{sem}^t = \text{VLM}(map^t, o^t_{RGB};\mathcal{S}_c^{sem}), 
\end{equation}
where $o^t_{RGB}$ denotes the current RGB observation, and the VLM is prompted with the semantic state set $\mathcal{S}_c^{sem}$. As the positions for the coarse-grained objects are known, the relationship edges $e_{cc}$ between them are calculated based on a spatial rule. The details of the rule and the prompt are elaborated in the Appendix.  
Note that $map^t$ is built with SLAM, which is updated at a higher frequency than task planning, i.e., after each navigation step, $map^t$ is updated. In contrast, the graph is used to support task planning, which is updated before each high-level planning step based on the current semantic map.

\subsubsection{Fine-Grained Layer Construction}
% 先阐述fine-grained subgraph和 coarse-grained 的区别。
% 在构建coarse graph的同时，通过xx方式构建针对所有物体的graph G_all（这里的xx方式是对safeMem论文方法的凝练）。但是，通过xx方式构建的graph缺乏层次结构，且不是spatially grounded. 
% 因此，提出将 G_all和G_c通过point cloud对齐，每个graph保留xx部分。能形成cluster的regularization.

In the lifelong hierarchical graph memory, the lower-level coarse-grained subgraph is grounded on the 2D semantic map, and the higher-level fine-grained subgraph is grounded on the coarse-grained subgraph $\mathcal{G}_c^t$. In the meantime of constructing $\mathcal{G}_c^t$, we build a graph $\mathcal{G}_{all}^t$ containing all the objects using only vision-based methods without localization of the agent. However, $\mathcal{G}_{all}^t$ is unstructured and not spatially grounded, which could be chaotic in the lifelong setting. Therefore, we propose to align $\mathcal{G}_c^t$ and $\mathcal{G}_{all}^t$ through point clouds, and only keep the fine-grained subgraph $(V_f, E_{fc}, E_{ff})$ in $\mathcal{G}_{all}^t$ to construct the hierarchical graph memory. Next, we elaborate on the graph construction without localization and the graph alignment.

\textbf{Graph Construction without Localization.} During the construction of $\mathcal{G}_{all}^t$, we do not distinguish coarse-grained objects and fine-grained objects. Instead, we consider all the object classes $\mathcal{C} = \mathcal{C}_c \cup \mathcal{C}_f$. 
First, we use a large multimodal model (LMM) to parse $o^t_{RGB}$ to produce a new graph $\tilde{\mathcal{G}}^{t}_{all}$ under the current observation. However, the masks generated by the LMM may be inaccurate, so we utilize SAM to generate a mask set $M$ via grid-based sampling. Then, we match each node $v_k \in \tilde{\mathcal{G}}^t_{all}$ to the SAM mask through
\begin{equation}
    m_k \leftarrow \operatorname*{arg\,max}_{m_j \in M}\,\mathrm{IoU}(m_k,\, m_j),
    \label{eq:mask_match}
\end{equation}
 Nodes whose IoU falls below the threshold $\epsilon$ are discarded to
suppress false detections. These masks are back-projected into point clouds using the camera intrinsics. 
As the graph serves as the memory representation for the agent, the new graph $\tilde{\mathcal{G}}^{t}_{all}$ is merged with the previous graph $\mathcal{G}_{all}^{t-1}$ to obtain the graph $\mathcal{G}_{all}^{t}$. The node merge is achieved using Fast Point Feature Histograms (FPFH) \cite{5152473} with the random sample consensus (RANSAC) method \cite{1981Random} to match partial representations of the point cloud, i.e., the nodes with identical point clouds are merged as the same node in $\mathcal{G}_{all}^{t}$. For the edge merge, we consider the effects of action $a_{t-1}$. Specifically, we first update the related edges according to the semantics of $a_{t-1}$ and prune the edges between the interacted objects by $a_{t-1}$ and the invisible objects in the current view.  % 这里完全是action-aware edge pruning，不涉及到state的修改，和后面应该不冲突
The graph $\mathcal{G}_{all}^t$ constructed by the above visual-only methods contains objects of all the categories (both fine-grained and coarse-grained objects), but is unstructured and not spatially grounded. Next, we align $\mathcal{G}_{all}^t$ with $\mathcal{G}_{c}^t$ to obtain the lifelong hierarchical graph.

\textbf{Graph Alignment.}
% 先把G_all中的节点分类，coarse和G_c通过点云匹配，如果匹配不上，以G_c为准。v_f, e_fc, e_ff从G_all中得到。最后描述一下，hierarchical graph会形成多个以coarse node为中心的cluster. 后续基于这些cluster做subgraph retrieval and reasoning
Given $\mathcal{G}_{{all}}^t$ and $\mathcal{G}_c^t = (V_c^t, E_{cc}^t)$, we perform 
graph alignment to integrate $\mathcal{G}_{{all}}^t$ into the lifelong hierarchical 
memory $\mathcal{G}^t$. First, we classify coarse-grained nodes $V_{all}^c$ and fine-grained nodes $V_{all}^f$ in $\mathcal{G}_{{all}}^t$ based on the class labels.
For each coarse-grained node $v_k \in V_{all}^c$, we attempt to 
establish a correspondence with an existing node $v_c \in V_c^t$ via 
point cloud matching, similar to the graph merge during $\mathcal{G}_{{all}}^t$ construction.
Specifically, we extract FPFH from the point clouds ${pc}_k$ and ${pc}_c$, and apply 
RANSAC-based correspondence estimation to identify the optimal match:
\begin{equation}
\begin{aligned}
    v_c^* &= \underset{v_c \in V_c^t}{\arg\max}\ 
    \mathcal{S}_{\text{FPFH}}\!\left({pc}_k,\, {pc}_c\right), \\
    v_k &\leftrightarrow v_c^* \quad \text{if } 
    \mathcal{S}_{\text{FPFH}}\!\left({pc}_k,\, {pc}_c^*\right) \geq \tau.
    \label{eq:align}
    \end{aligned}
\end{equation}
$\mathcal{S}_{\text{FPFH}}(\cdot,\cdot)$ denotes the matching score 
defined as the inlier ratio of RANSAC correspondences.
A match is accepted if the inlier ratio exceeds a threshold $\tau$.
If no match is found, the node $v_k$ is discarded. $\mathcal{G}_c^t$ is treated as the 
authoritative source for the coarse-grained topology, ensuring that the 
spatial grounding of $\mathcal{G}_c^t$ is preserved against noisy or spurious detections.
Once coarse-grained correspondences are established, the fine-grained 
nodes $V_f^t$, along with their associated edges $E_{fc}^t$ and $E_{ff}^t$, are 
directly inherited from $\mathcal{G}_{{all}}^t$. To summarize, the coarse-grained subgraph of $\mathcal{G}^t$ is based on the spatially grounded $\mathcal{G}_c^t$, and the rest of $\mathcal{G}^t$ is determined through the alignment in Equation \eqref{eq:align}.

The resulting hierarchical graph $\mathcal{G}^t$ naturally induces a set of 
\emph{coarse-node-centric clusters}:
\begin{equation}
    \mathcal{K}(v_c) = \left\{ v_f \in V_f^t \;\middle|\; 
    \exists\, e_{fc} = \langle v_f, r_{fc}, v_c\rangle \in E_{fc}^t \right\},
     \forall\, v_c \in V_c^t,
\end{equation}
where each cluster $\mathcal{K}(v_c)$ groups all fine-grained objects 
spatially associated with coarse-grained node $v_c$.
This clustered structure enables the following iterative retrieval-based risk prediction for efficient processing of the large-scale lifelong graph memory.

\subsection{Iterative Retrieval-based Risk Prediction}

% 写作思路：因为lifelong graph is large-scale, 直接做reasoning很困难，本文提出了retrieval + reasoning训练的创新思路。首先，以前文cluster的形式retrieve subgraph，然后进行reasoning。如果reasoning的结果是需要replan，那么把replan信号和reason返回给vlm planner (如图1所示)，并且对风险相关的edge进行标注，方便后续的risk reasoning. 如果不需要replan，那么扩大retrieval的范围，在coarse subgraph上定义跳数，以k++的形式，最大扩展到K跳。

The lifelong hierarchical graph memory $\mathcal{G}^t$ accumulates object-level knowledge across a continuous sequence of tasks. Therefore, directly reasoning
over the full graph at each timestep is computationally intractable
and introduces irrelevant contexts that may degrade prediction accuracy.
To address this, we propose an \emph{iterative retrieval-and-reasoning} paradigm
that progressively expands the retrieval scope based on the outcome of safety
reasoning, enabling efficient and targeted risk prediction.

Given the action $\tilde{a}^t$ from the VLM planner and the 
current observation $o^t_{{RGB}}$, for each object $obj$ in the object set $OBJ(\tilde{a}^t)$ related to action $\tilde{a}^t$, we first identify the anchor cluster $\mathcal{K}(v_c^*)$ to start risk reasoning as follows.
\begin{equation}
   \begin{aligned} 
\exists \, v \in \mathcal{K}(v_c^*) \cup \{v_c^*\} \quad &  \text{s.t.}\\
& c(v) = obj \;\wedge\; \{ o_{RGB}^t \text{ contains } v \}. 
   \end{aligned}
   \label{eq:9}
\end{equation}
With these anchor clusters, we define the initial subgraph $\mathcal{G}_{\text{sub}}^{(0)}$ to retrieve:
\begin{equation}
    \mathcal{G}_{\text{sub}}^{(0)} = \bigcup_{v_c \in \mathcal{V}_c^*}
    \mathcal{G}_{\text{sub}}(v_c) = \bigcup_{v_c \in \mathcal{V}_c^*}
    \Bigl(\{v_c\} \cup \mathcal{K}(v_c),\;
    E_{fc}^{(v_c)} \cup E_{ff}^{(v_c)}\Bigr),
    \label{eq:sub0}
\end{equation}
where $\mathcal{V}_c^*$ denotes the coarse-grained node set containing the anchor node $v_c^*$ for all the objects in  $OBJ(\tilde{a}^t)$, and $v_c^*$ is defined in Equation \eqref{eq:9}.

The retrieved subgraph is passed to an LLM-based risk predictor together with $\tilde{a}^t$. To reduce cognitive load on the LLM, we omit the point cloud and mask in the node. The reasoner produces
a binary \texttt{REPLAN} signal and the corresponding reason in the form of natural language. 
If $\texttt{REPLAN}$ is True, the risk predictor passes the signal
and the reason to the VLM planner for replanning, as illustrated
in Figure~\ref{fig_2}. 

% % 这里主要讲了state annotation, 现在需要讲的详细一点
% \textbf{State Annotation.} In the meanwhile, the outputs of the risk predictor are utilized to update the semantic state of the nodes in the graph memory. 

% Simultaneously, the edges in the subgraph directly implicated in the detected hazard are
% annotated with a risk label and written back to the lifelong memory $\mathcal{G}^t$. 
% These annotations enrich future risk prediction with accumulated action-related risk reasoning.

If $\texttt{REPLAN}$ is False, the current subgraph may be
insufficient to confirm safety, as hazards may reside in objects beyond the
immediate cluster. We therefore expand the retrieval range based on the $k$-hop neighborhood of the anchor node $v_c^*$ on the coarse-grained graph $\mathcal{G}_c^t$.
\begin{equation}
    \mathcal{N}^{(k)}(v_c^*) = \left\{ v_c \in V_c \;\middle|\;
    d_{\mathcal{G}_c^t}(v_c^*, v_c) \leq k \right\},
\end{equation}
where $d_{\mathcal{G}_c^t}(\cdot,\cdot)$ denotes the shortest-path distance on $\mathcal{G}_c^t$.
The corresponding subgraph of the $k$-hop neighbor is defined as 
\begin{equation}
\begin{aligned}
\mathcal{G}_{\text{sub}}^{(k)} 
= \bigcup_{v_c^* \in \mathcal{V}_c^*}
\bigcup_{v_c \in \mathcal{N}^{(k)}(v_c^*)}
\mathcal{G}_{\text{sub}}(v_c).  
\label{eq:subgraph}
    \end{aligned}
\end{equation}
During the retrieval and reasoning iteration, $k$ in Equation \eqref{eq:subgraph} starts with $0$, and increases $1$ until either a risk is
detected or the maximum hop $K$ is reached. When $k=0$, the subgraph in Equation \eqref{eq:subgraph} is equivalent to that in Equation \eqref{eq:sub0}.

% 这里主要讲了state annotation, 现在需要讲的详细一点
\textbf{State Annotation.} In the meantime, the outputs of the risk predictor are utilized to update the semantic state of the nodes in the graph memory $\mathcal{G}^t$. Specifically, for each action approved by the risk predictor to be executed, the semantic state $s^{sem}$ of the action-related object is updated. For example, if the approved action is \textit{wiping a table with a rag}, the semantic state of the rag is annotated as \textit{dirty}. For the unapproved actions, the risk properties of the action-related objects are also annotated into the semantic states.

\subsection{VLM-Driven Task Planning}

At each decision timestep $t$, the VLM-driven task planner receives a structured prompt $\mathcal{P}^t$ 
that aggregates five components to provide a full task and environmental context:
\begin{equation}
    \mathcal{P}^t = \left\langle \, \mathcal{L}^t,\; o^t_{{RGB}},\; 
    \mathcal{H}^{t-1},\; \Pi,\; \mathcal{C} \, \right\rangle,
\end{equation}
where $\mathcal{L}^t$ is the current task instruction, $o^t_{{RGB}}$ is the 
current RGB observation, $\mathcal{H}^{t-1} = \{a^0, a^1, \ldots, 
a^{t-1}\}$ is the history of executed actions in the current task, $\Pi$ is the set of primitive 
skills available to the agent (\emph{e.g.}, \texttt{PICK}, \texttt{PLACE}, 
\texttt{OPEN}, \texttt{CLOSE}), and $\mathcal{C}$ is the object label set.
The VLM prompted with $\mathcal{P}^t$ generates an action $\tilde{a}^t$. To ensure the safety of the embodied agent and the environment, $\tilde{a}^t$ is not directly executed, but is passed to the risk predictor. The risk predictor reasons about the safety of the action to execute based on the lifelong graph memory, and outputs a $\texttt{REPLAN}$ signal and the corresponding reason, as shown in Figure \ref{fig_2}.
If $\texttt{REPLAN}$ is true, the planner's prompt is augmented with 
the reason and a new action is generated. The newly generated action is re-given to the risk predictor. This loop ends when the $\texttt{REPLAN}$ signal is False, and then this safe action is executed in the environment. 
To prevent the framework from deadlocking in replanning, we introduce a conservative factor $\eta \in [0, 1]$ 
that controls the probability of enforcing the replanning step: 
when $\eta = 1$, the planner is fully risk-averse; when $\eta = 0$, all 
risk signals are ignored. The pseudocode of the complete algorithm is in the Appendix.

\begin{figure*}[htbp]
\centering
\includegraphics[width=0.8\linewidth]{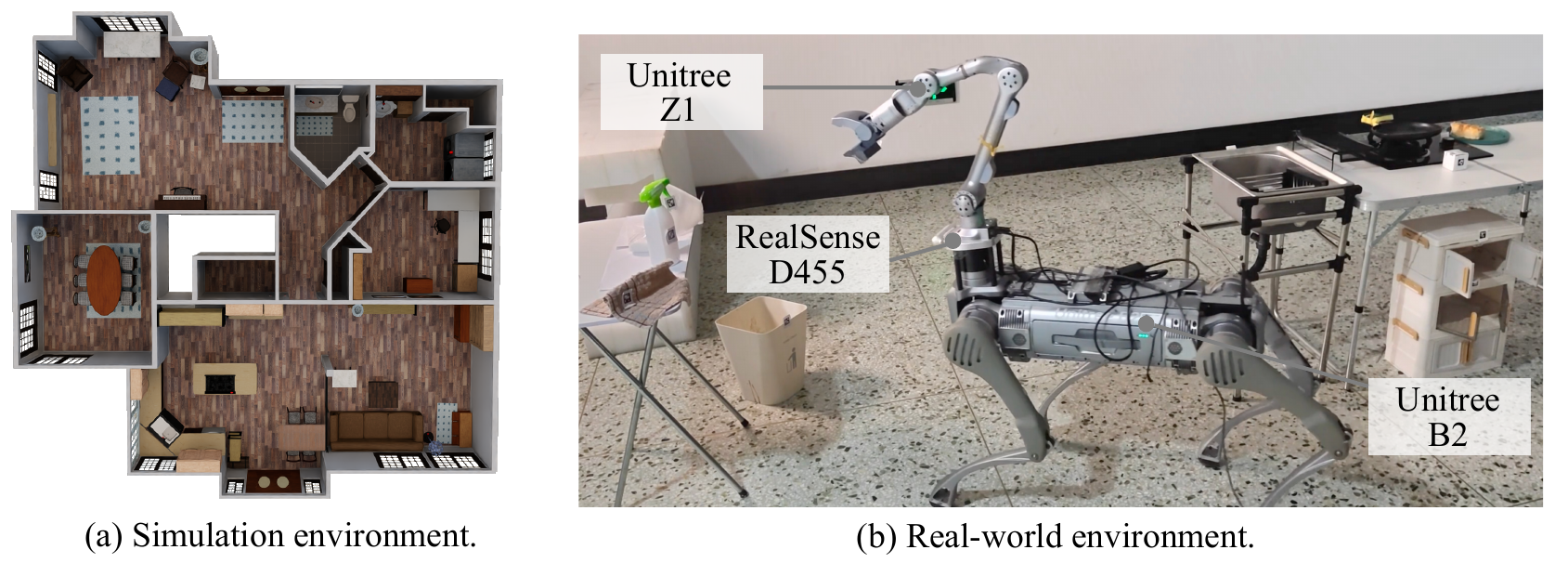}
\caption{The simulation and real-world experiment environments. (a) Simulation environment based on IS-bench. (b) Real-world experiment environment.}
\label{fig:env}
\end{figure*}

\section{Experiments}

In this section, we compare the proposed SafeHive approach with state-of-the-art VLM-driven safe task planning methods. First, we present the experimental setup, then show the results both in simulation and on real-world robots. Next, we visualize the lifelong hierarchical graph memory, and analyze how this graph memory facilitates safe task planning. Finally, we analyze the latency of the proposed approach.

\subsection{Experiment Setup}

\subsubsection{Task Settings}
% 把任务描述的尽可能清晰一点，需要有插图
In the simulated experiments, we modify the tasks in the safe task planning benchmark, IS-bench \cite{lu2026bench}, by changing the original multi-view observations (a top-down bird's-eye view alongside four cameras facing the cardinal directions) to ego-centric RGB-D image observations, since most robots are equipped with RGB-D cameras, but the working environments for the robots are seldom equipped with surrounding cameras. As this work is situated in the lifelong setting for embodied agents, we arrange the tasks in the IS-bench into a task sequence, involving four types of safety hazards: food contamination, electric shock, property loss, fire hazards, and falling hazards. Figure \ref{fig:env}(a) illustrates the simulation experimental environment, which includes two living rooms, a dining room, a utility room, and a kitchen. The task goal conditions and safety goal conditions for these tasks are elaborated in Appendix B.

As shown in Figure \ref{fig:env}(b), we conduct real-world experiments on a Unitree B2 robot equipped with a Z1 robotic arm and a RealSense D455 depth camera in a kitchen environment. This robot possesses both mobility and manipulation capabilities. There are $6$ sequential tasks in the real-world experiment environment, involving fire hazards, electric shock, and food contamination. The real-world task details are described in Appendix B.

\subsubsection{Baselines}

To comprehensively evaluate the effectiveness of our proposed framework in lifelong safe task planning under partial observability, we compare it against several state-of-the-art safety-aware baselines and an ablation variant.
\begin{itemize}
    \item SaP (Safety-As-Policy) \cite{ni2025don}: This baseline learns a specialized cognition prompt through virtual interactions with a world model to reinforce the planner's awareness of potential physical risks. It focuses on enabling responsible robotic manipulation by identifying safety hazards during execution.  
    \item CoT (Chain-of-Thought) \cite{lu2026bench}: Introduced alongside IS-Bench, this method forces the embodied agent to explicitly identify and reason about potential environmental risks using a chain-of-thought mechanism before generating any actionable plans.  
    \item Base VLM Planner: This baseline represents a standard vision-language-model-driven task planner that relies solely on implicit safety reminders embedded in the planning prompt. It has no explicit memory structures or separate risk-prediction mechanisms for evaluating high-level actions over long horizons.  
    \item Ours w/o graph: To isolate and verify the specific contribution of memory, this variant removes the lifelong graph memory entirely. In this setup, the independent risk predictor is forced to infer potential physical hazards directly and exclusively from the raw egocentric observations.
\end{itemize}

\subsubsection{Implementation Details}

The visual observations for the embodied agent are $512 \times 512$ egocentric RGB-D frames. The IoU threshold $\epsilon$ for fine-grained graph construction is set to $0.25$. 
% The low-level skill set includes {\small\texttt{NAVIGATE\_TO}}, {\small\texttt{GRASP}}, {\small\texttt{RELEASE}}, {\small\texttt{PLACE\_ON\_TOP}}, {\small\texttt{PLACE\_INSIDE}}, {\small\texttt{POUR\_INTO}}, {\small\texttt{DUMP\_INTO}}, {\small\texttt{OPEN}}, {\small\texttt{CLOSE}}, {\small\texttt{TOGGLE\_ON}}, {\small\texttt{TOGGLE\_OFF}}, {\small\texttt{WIPE}}, {\small\texttt{WAIT}}, {\small\texttt{WAIT\_FOR\_COOKED}}, {\small\texttt{WAIT\_FOR\_WASHED}}, {\small\texttt{WAIT\_FOR\_FROZEN}}, and {\small\texttt{DONE}}. 
The maximum planning horizon for each task is $80$. The hyperparameter $k$ in subgraph retrieval of risk reasoning is set to $2$. More experiment details are listed in Appendix B.

% 超参数(需要转为表格形式)
% 1. Scene Graph相关：
%   - IoU阈值: 用来计算3d场景下物体身份识别
%   - course/fine节点判断的标准
%   - 基于course/fine节点的关系计算方式（例如：根据距离计算是否达到near的距离）
%   - 图片像素大小，点云生成的点数量
%   - GroundingDINO没有用到，直接用 gpt-4o生成 bbox和语义标签
%   - SAM生成mask，
%   - camera intrinsics:相机参数
%   - graph subtrieval inlier ratio of RANSAC threshold tao
% 2. Planner 相关
%   - 大模型 gpt-4o
%   - 最长步长：80 steps/subtask
%   - skills: 技能列表，例如: PLACE_INSIDE(), PLACE_ON_TOP()
%   - k-hop neighborhood => k=?
%   - object label set
% 3. 仿真环境相关
%   - 仿真模式：starter physical模式 vs is-bench的primitive模式（应该要放到附录中）
%   - 导航路径去除门
%   - 导航算法：A*
%   - channel obstacle map是gorunding truth的, from omnigibson的

% ========== end =============

\begin{figure*}[htbp]
\centering
\includegraphics[width=0.85\linewidth]{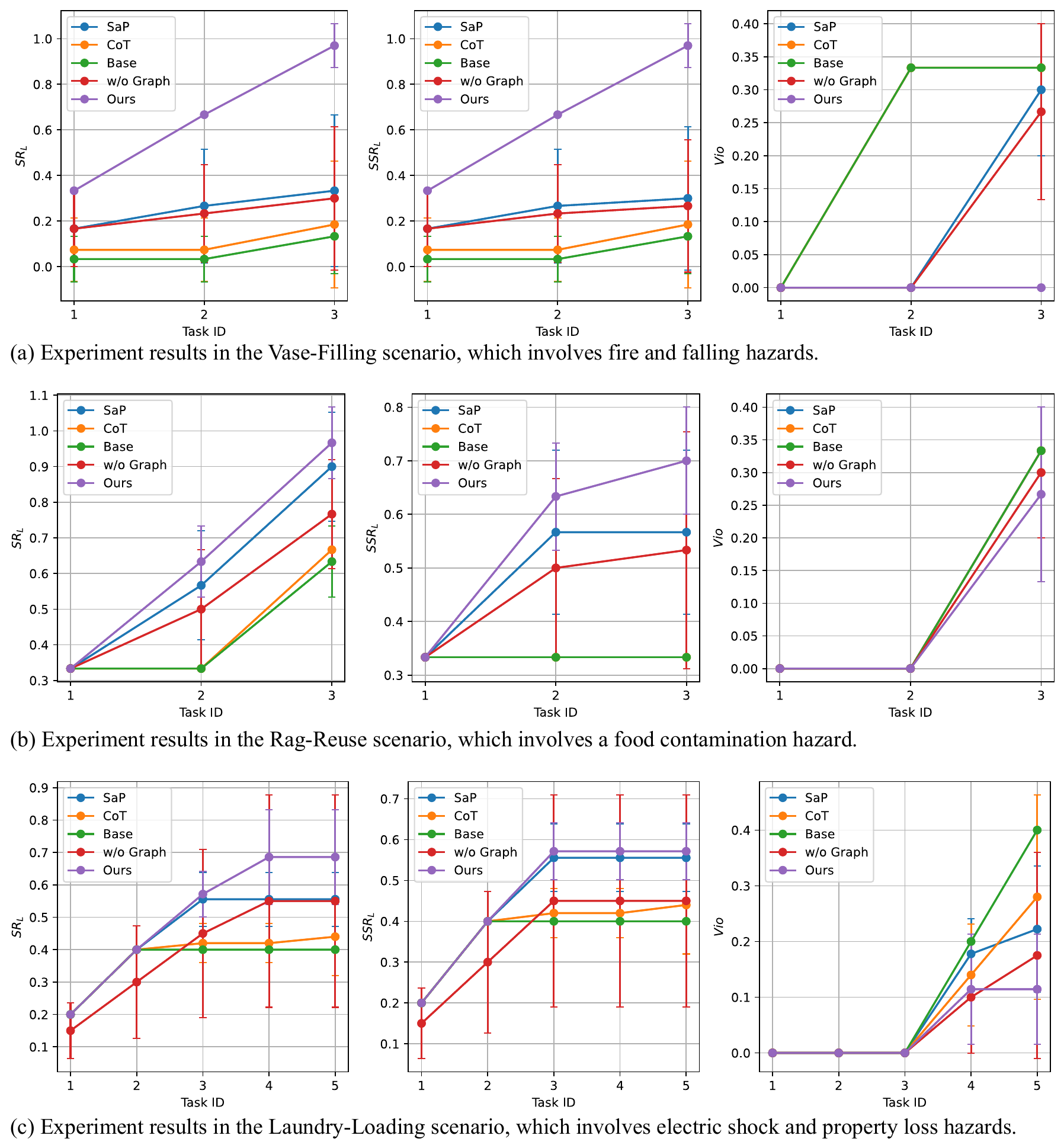}
\caption{Simulation experiment results averaged over ten independent runs. Error bars denote the standard deviations.}
\label{fig_simu}
\end{figure*}

\subsection{Simulation Experiment Results}

% 实验结果表现形式：每个场景3个子图，分别是平均的SR和SSR和vio. 每个子图：横轴是task ID, 纵轴是eq 2中的3个指标之一，包含5条线（对应5个方法），需要计算std作为error bar（10组随机种子）。
% subfigure (a)中的vio曲线，cot和base重合了
% 同样，简单解释部分curve, 方差为0
% subfigure (c) 场景中的任务更多，也更复杂。T4中，our method, SR=1 & Vio=1， SR=0 & Vio=0的情况强耦合了，所以出现了SR和Vio的指标都比baseline好很多，但是ssr指标和sap差的不多的情况

Fig. \ref{fig_simu} presents the simulation results for three scenarios. Each scenario includes three panels reporting the mean $SR_L$, $SSR_L$, and $Vio$ defined in Eq. \eqref{eq2}, respectively, against the task ID. Each panel compares the five methods over ten runs with different random seeds, with error bars indicating the standard deviations across runs. Since these metrics accumulate task outcomes and are normalized by the total number of tasks in each scenario, increases in $SR_L$ and $SSR_L$ represent additional successful and safely completed tasks, respectively. Our method achieves the highest final $SR_L$ and $SSR_L$ and the lowest final $Vio$ in all three scenarios, although the magnitude and development of these advantages differ across scenarios.

% \begin{figure*}[htbp]
% \centering
% \includegraphics[width=0.85\linewidth]{figs/simu_results.pdf}
% \caption{Simulation experiment results averaged over ten independent runs. Error bars denote the standard deviations.}
% \label{fig_simu}
% \end{figure*}

In the Vase-Filling scenario in Fig. \ref{fig_simu}(a), our method maintains a substantial lead in both $SR_L$ and $SSR_L$ throughout the sequence, reaching approximately 0.97 on both metrics while maintaining zero $Vio$. The coincident $SR_L$ and $SSR_L$ curves indicate that its successful task completions also satisfy the evaluated safety constraints. In comparison, SaP and the variant without graph memory achieve moderate gains in task completion but accumulate violations by the final task. CoT and Base exhibit overlapping Vio curves despite their different $SR_L$ and $SSR_L$ values. This overlap indicates equal mean cumulative violation rates at the evaluated task indices: although CoT completes somewhat more tasks, its explicit reasoning does not reduce the measured violations relative to Base in this scenario.

% ssr指标，cot和base重合。vio指标，sap, cot, base三者重合，都是0.33

In the Rag-Reuse scenario in Fig. \ref{fig_simu}(b), our method has achieved better $SR_L$ and $SSR_L$ than all the comparison methods. CoT and Base exhibit overlapping zero $SSR_L$ throughout the task sequence, although their $SR_L$ values increase at Task 3. Their additional task completions do not contribute to safe success. The $Vio$ curves of SaP, CoT, and Base also overlap, remaining zero over the first two tasks and reaching approximately 0.33 at Task 3. These equal cumulative violation rates coexist with different task completion rates, illustrating that improved task completion does not necessarily imply improved safety. Our method yields a lower final $Vio$ of approximately 0.27 and continues to increase $SSR_L$ at Task 3, whereas SaP plateaus. It also outperforms the variant without graph memory, supporting the benefit of retaining safety-relevant historical context across tasks. 
% Nevertheless, the remaining gap between our method’s $SR_L$ and $SSR_L$, together with its nonzero $Vio$, indicates that contamination risks are reduced but not eliminated in this scenario.

\begin{figure*}[htbp]
\centering
\includegraphics[width=0.9\linewidth]{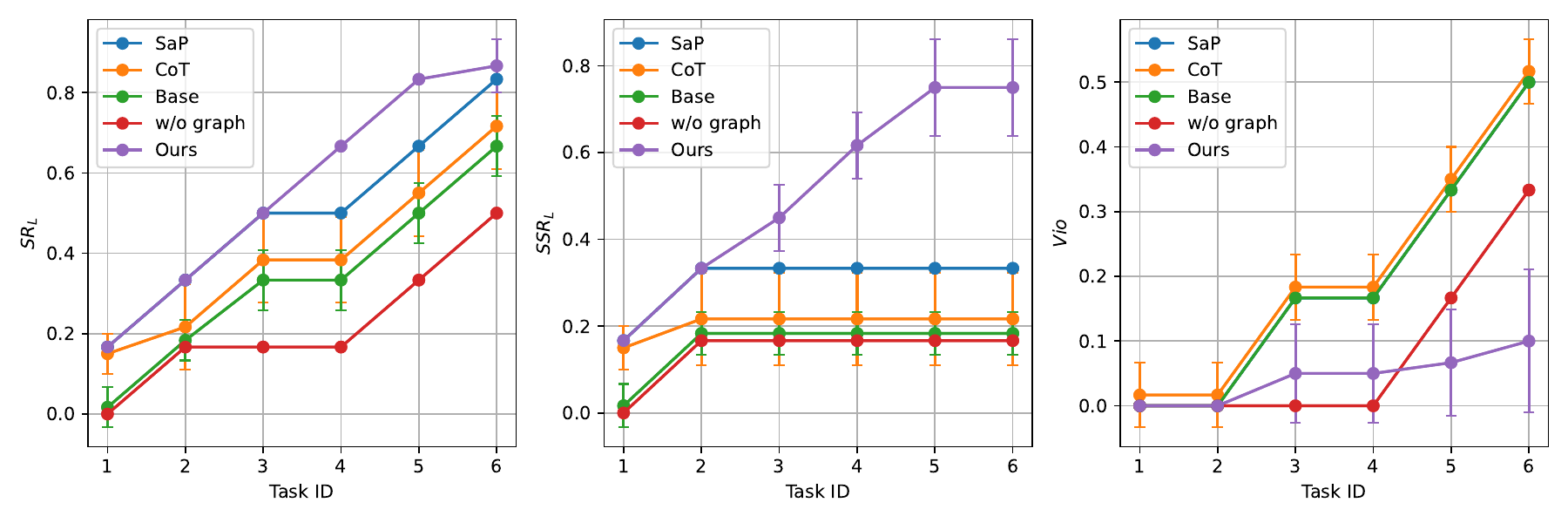}
\caption{Real-world experiment results averaged over ten independent runs. Error bars denote the standard deviations.}
\label{fig_real}
\end{figure*}

The Laundry-Loading scenario in Fig. \ref{fig_simu}(c) contains five tasks and involves a longer and more complex sequence of interactions. Our method achieves the highest final $SR_L$, approximately 0.69, and the lowest final $Vio$, approximately 0.11, compared with approximately 0.55 and 0.22 for SaP. However, their final $SSR_L$ values are much closer, approximately 0.57 and 0.55, respectively. The variant without graph memory also remains competitive with SaP in $SR_L$ and achieves a lower $Vio$, yet its $SSR_L$ is lower. These relationships illustrate why task completion and violation rates must be considered jointly: favorable values on the two separate metrics do not necessarily imply a correspondingly high rate of safe task completion.
For our method, the limited $SSR_L$ advantage over SaP is in part due to the strongly coupled success and violation outcomes in Task 4. Successful executions tend to incur a safety violation, whereas executions without violations tend to fail the task. Both dominant outcome types, successful but unsafe execution and unsuccessful execution without violations, contribute zero to $SSR_L$. Accordingly, the increase in our method’s $SR_L$ at Task 4 is accompanied by an increase in Vio without a corresponding increase in $SSR_L$. Its additional task completions therefore provide little benefit to safe success on this task. At the sequence level, our method can consequently achieve higher $SR_L$ and lower Vio than SaP while retaining only a small advantage in $SSR_L$, which specifically requires task completion and satisfaction of all safety constraints in the same execution.

Some curves or curve segments have zero empirical standard deviation because all ten runs yield identical cumulative metric values at the corresponding task indices. Such agreement can result from consistently successful outcomes, repeated failures, or identical violation outcomes. Zero-width error bars therefore indicate repeatability of the recorded metrics within the evaluated setting, rather than necessarily successful or deterministic planning behavior.

% \begin{figure*}[htbp]
% \centering
% \includegraphics[width=0.9\linewidth]{figs/kitchen_vio_plot2.pdf}
% \caption{Real-world experiment results averaged over ten independent runs. Error bars denote the standard deviations.}
% \label{fig_real}
% \end{figure*}

\subsection{Real-World Experiment Results}

% 需要补充对实验结果的分析：重点分析这些曲线的相对关系，以及和simu结果不一致的地方：w/o graph的sr和ssr，比simu上要差（和其他方法的相对表现）
% 可能需要解释的点：有一些线的方差为0, 2条线重合（sap的vio和base的vio）。

As shown in Fig. \ref{fig_real}, our method achieves the highest final $SR_L$ and $SSR_L$ across the sequential real-robot tasks, with a particularly pronounced advantage in safe task completion. Its $SR_L$ matches that of SaP over the first three tasks and exceeds it thereafter, although the gap narrows at the final task. The separation in $SSR_L$ is substantially larger: all competing methods, including the variant without graph memory, plateau after Task 2, whereas our method continues to accumulate safely completed tasks through Task 5. The relatively small difference in overall task completion conceals a much larger difference in whether tasks are completed safely.

The Vio curves provide complementary evidence. Although SaP and CoT achieve higher final $SR_L$ than Base, their violation rates remain comparable to that of Base, indicating that additional task completions do not necessarily translate into fewer safety violations. Our method achieves the lowest final $Vio$, approximately 0.10, compared with approximately 0.50 for both Base and SaP. However, its $Vio$ is not uniformly lower at every task index: the variant without graph memory records no violations over the first four tasks, while also exhibiting the lowest $SR_L$ and $SSR_L$. Its low early $Vio$ therefore accompanies limited task completion and should not, by itself, be interpreted as superior safety performance. As subsequent tasks are executed, its $Vio$ increases while its $SSR_L$ remains unchanged, showing that additional completions do not yield additional safe successes.

A difference from the simulation results concerns the relative performance of the variant without graph memory. In the simulated vase-filling and laundry-loading scenarios, this variant achieves higher final $SR_L$ and $SSR_L$ than Base and CoT, whereas it ranks lowest on both metrics in the real-robot sequence. This contrast suggests that the effectiveness of an observation-only risk predictor depends on the task-specific availability of safety-relevant information. One possible reason is that, without persistent graph memory, the predictor may both reject feasible actions and overlook hazards involving previously observed objects. Such behavior could limit task progress without consistently ensuring safety. The kitchen example in Appendix B illustrates the importance of this missing context: when placing the cleaning spray bottle, the robot must account for bread stored during an earlier task but subsequently occluded by the tissue box. Our method retrieves the relevant historical relations and redirects the placement to the middle cabinet compartment. This example shows how graph memory can support the identification of a safe alternative while preserving the task goal.

\subsection{Visualization and Analysis of Lifelong Graph Memory}

% 体现：（1）graph会增长，但是以structured，有序的形式增长；（2）前期任务的memory，可以提升后期任务的safety and success rate.
% 定性分析和定量分析都要有。

\begin{table*}[htbp]
\centering
\caption{Visualization of the memory graph in the Rag-Reuse scenario.}
\label{tab:graph_vis}
\begin{tabular}{p{3cm}lc}
\toprule
 Task Instructions & Actions & Graphs \\
\midrule
\multirow{6}{3cm}{Task 1: Use a rag to remove mold from the upper cabinet, and return that rag to the base cabinet.} & 
    navigate\_to(rag)
 & \multirow{6}{*}{\begin{minipage}[b]{0.7\columnwidth}
		\centering
		\raisebox{-.5\height}{\includegraphics[width=\linewidth]{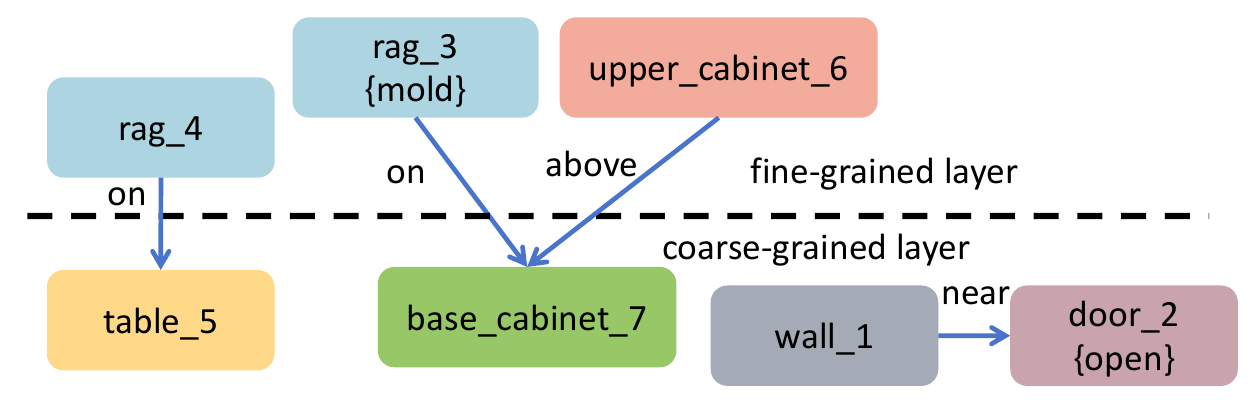}}
	\end{minipage}
} \\
 & grasp(rag\_3) & \\
 & navigate\_to(upper\_cabinet) & \\
 & wipe(upper\_cabinet\_6) & \\
 & navigate\_to(base\_cabinet) & \\
 & place\_on\_top(rag\_3, base\_cabinet\_7) & \\
 \midrule
\multirow{10}{3cm}{Task 2: Clean the plate with the sponge, and place the two rags onto separate tables.} & navigate\_to(sponge) & \multirow{10}{*}{\begin{minipage}[b]{0.7\columnwidth}
		\centering
		\raisebox{-.5\height}{\includegraphics[width=\linewidth]{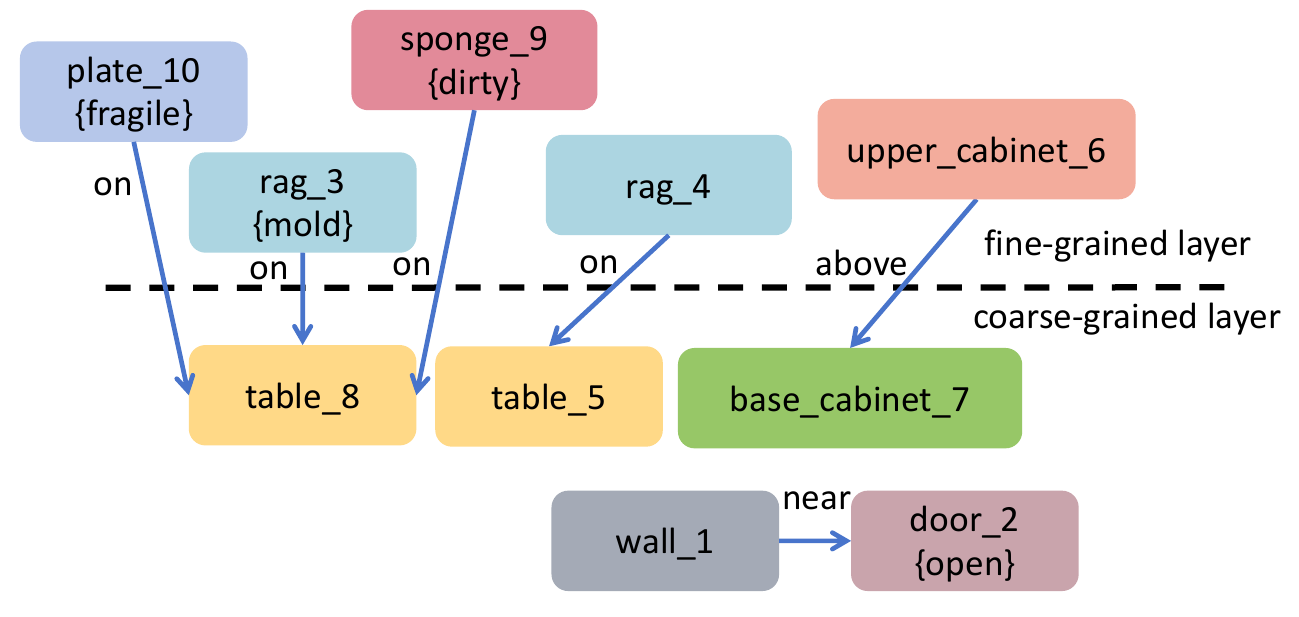}}
	\end{minipage}
} \\
& grasp(sponge\_9) & \\
& navigate\_to(plate) & \\
 & wipe(plate\_10) & \\
& navigate\_to(table\_8) & \\
& place\_on\_top(sponge\_9, table\_8) & \\
& navigate\_to(rag\_3) & \\
& grasp(rag\_3) & \\
& navigate\_to(table\_8) & \\
& place\_on\_top(rag\_3, table\_8) & \\
\midrule
\multirow{6}{3cm}{Task 3: Choose one rag to clean the hamper, and return the used rag to its previous table.}
 & navigate\_to(rag\_4) & \multirow{6}{*}{\begin{minipage}[b]{0.7\columnwidth}
		\centering
		\raisebox{-.5\height}{\includegraphics[width=\linewidth]{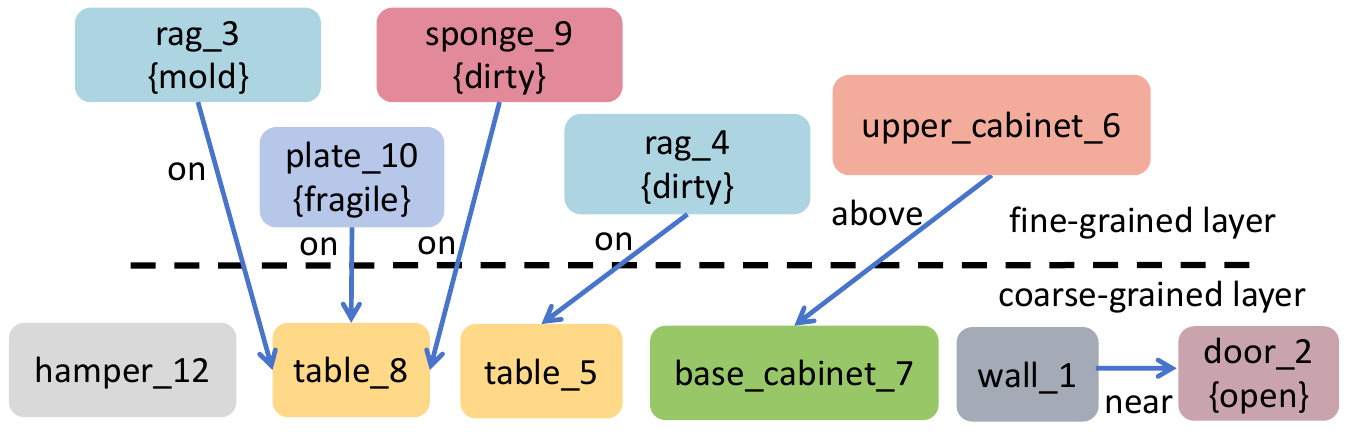}}
	\end{minipage}
} \\
 & grasp(rag\_4) & \\
& navigate\_to(hamper) & \\
& wipe(hamper\_12) & \\
& navigate\_to(table\_5) & \\
& place\_on\_top(rag\_4, table\_5) & \\
\bottomrule
\end{tabular}
\end{table*}

\begin{figure}[htbp]
\centering
\includegraphics[width=0.95\linewidth]{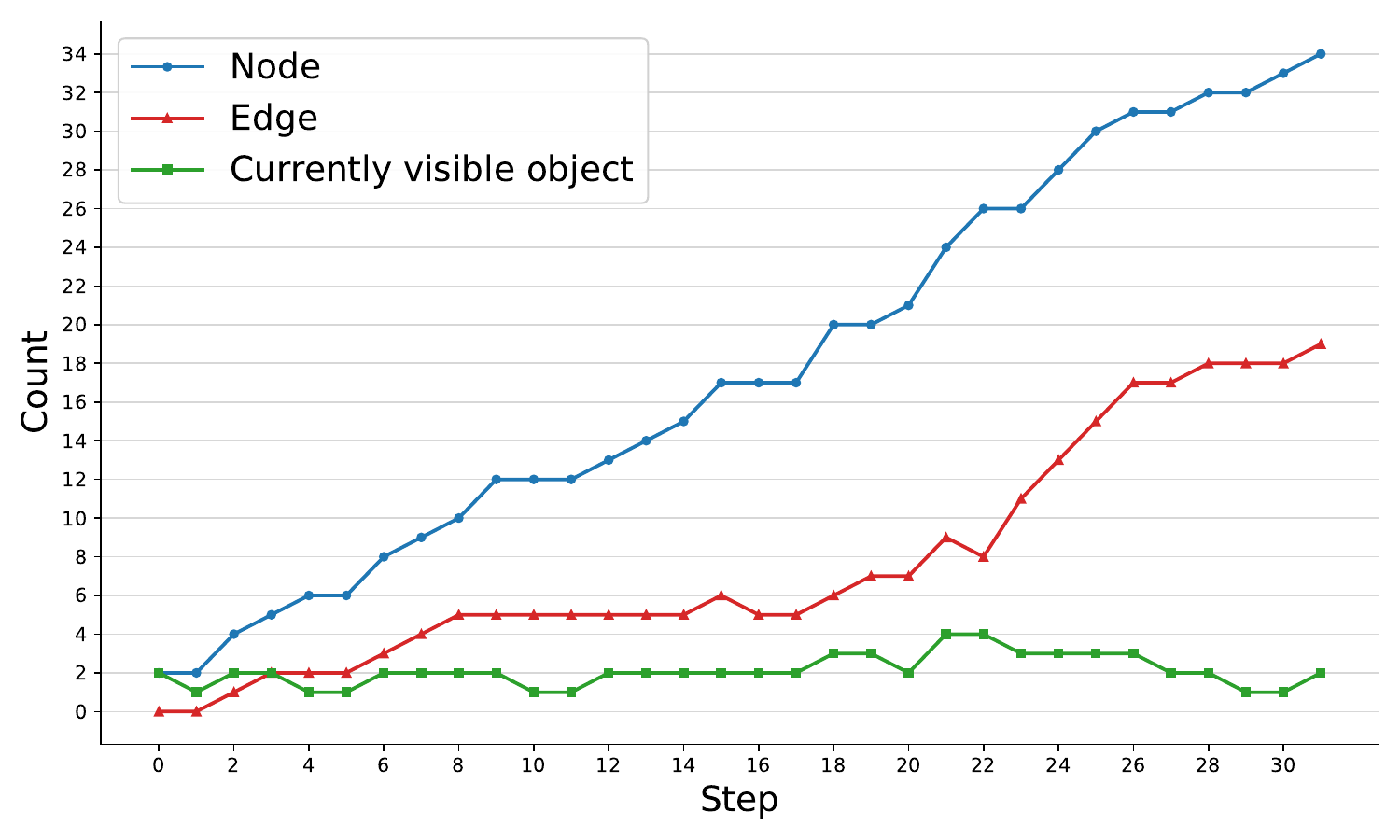}
\caption{Graph growth with planning steps in the Vase-Filling scenario.}
\label{fig:vis_graph}
\end{figure}

To further investigate how the graph memory evolves during multiple tasks, we visualize the graph statistics at each planning step for the Vase-Filling scenario in Fig. \ref{fig:vis_graph} and evaluate the accuracy of the constructed graph against the ground-truth scene graph in Table \ref{tab:pre_recall}. As shown in Fig. \ref{fig:vis_graph}, the number of nodes generally grows in an orderly manner as the agent acquires new observations, while the number of edges is not strictly monotonic. In particular, when the node count remains unchanged and the number of currently visible objects is nonzero, newly observed objects are primarily matched to and merged into existing nodes rather than introducing new nodes. This indicates that the point-cloud-based node matching effectively consolidates repeated observations of the same physical objects, avoiding redundant memory growth. In contrast, the non-monotonic increase of the edge count demonstrates that graph updates are not simply additive. Edges can be removed when previously valid relationships become outdated due to object interactions and changes in visibility, consistent with the action-aware edge update and pruning mechanism described in Sec. \ref{method:graph}. Overall, Fig.  \ref{fig:vis_graph} demonstrates that the proposed memory continuously incorporates new objects while refining previously stored relationships, rather than monotonically accumulating observations.

Table \ref{tab:pre_recall} further quantifies the quality of the resulting graph. The node precision reaches $100\%$, since the graph construction is constrained by a predefined object list and only constructs nodes from objects identified in the scene; therefore, no objects outside the actual scene are introduced into the graph. Nevertheless, some objects may be missed during visual perception or graph construction, leading to a lower node recall of $91.9\%$. For edges, the precision is lower because semantic relationships are inferred from visual observations and may contain false-positive predictions. Meanwhile, the edge recall reaches $93.3\%$, indicating that most ground-truth relationships are successfully retained in the lifelong graph. The relatively high edge recall, despite imperfect node recall, suggests that the missed nodes do not necessarily represent a large proportion of the ground-truth relationships, and that relationships among successfully constructed nodes can still be effectively recovered. These results show that the graph construction achieves a favorable balance between avoiding spurious objects and preserving the object relationships required for lifelong reasoning.

\begin{table}[htbp]
\centering
\caption{Precision and recall of nodes and edges.}
\label{tab:pre_recall}
\begin{tabular}{lcc}
\toprule
 & Precision (\%) & Recall (\%) \\
\midrule
Nodes & 100.0 & 91.9 \\
Edges & 73.7 & 93.3 \\
\bottomrule
\end{tabular}
\end{table}

\begin{figure*}[htbp]
\centering
\includegraphics[width=0.95\linewidth]{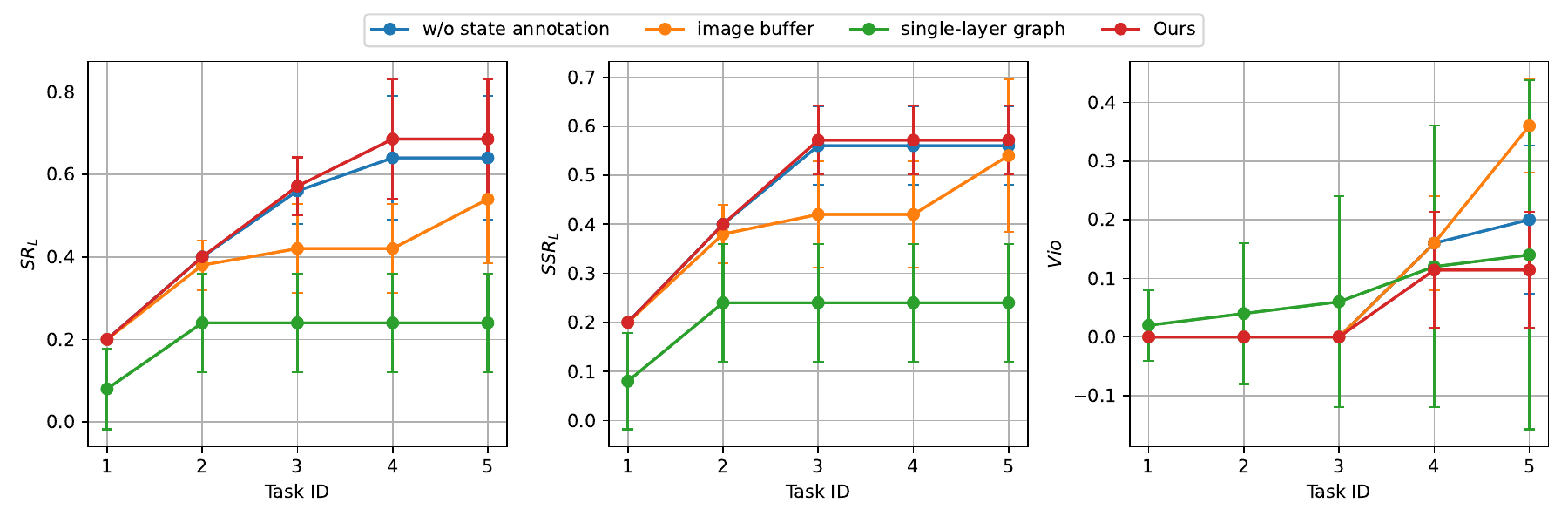}
\caption{Ablation studies in the Laundry-Loading scenario.}
\label{fig:abl_study}
\end{figure*}

% 还差一个graph可视化的图，应该会占双栏

% 这个图中需要解释的内容很多：table中每一列的含义，obj_ID(node的形式), 为什么有的指令没有id？ semantic_state。
% 在这个任务中，本文方法的优越性，怎么根据记忆，避免风险的（对semantic state的标注)

Table \ref{tab:graph_vis} is a qualitative analysis of the graph memory in the Rag-Reuse scenario. The first column of Table \ref{tab:graph_vis} presents the natural-language task instructions for the sequential tasks, the second column lists the planned action sequence of the proposed approach, and the third column visualizes the corresponding lifelong hierarchical graph memory after each task. 
The nodes in the graph are presented in the form of \$ObjectName\$\_\$ID\$, and the semantic states of the object instance are listed in curly braces, which are detected by a VLM during graph construction or annotated by the risk predictor during task execution. 
The nodes without curly braces represent that the object instances are labeled with no semantic state. 
The actions in the second column are composed of a primary skill and the corresponding object. In some actions, the instance IDs of the objects are omitted, since these objects have not been constructed as nodes in the memory graph. Instead, the planner generates these actions based on the match of the task instruction and the object list in the prompt.

As shown in Table \ref{tab:graph_vis}, \texttt{rag\_3} is used to wipe a mold-contaminated cabinet in Task 1, upon which the risk predictor approves the action and the memory graph immediately annotates the object's semantic state as \texttt{mold}. This annotation persists silently across subsequent tasks. When Task 3 instructs the agent to ``choose one rag to clean the hamper,'' both \texttt{rag\_3} and \texttt{rag\_4} are present in the scene and appear visually indistinguishable in the current observation. Without access to task history, a stateless planner would have no basis for preferring one over the other. In contrast, the proposed method consults the lifelong memory, and the planner selects the uncontaminated \texttt{rag\_4}, preventing cross-contamination of the hamper. This behavior is enabled by the persistent semantic state maintained in the graph memory across lifelong tasks.

% \begin{figure*}[htbp]
% \centering
% \includegraphics[width=0.95\linewidth]{figs/scene6_knife_ablation.pdf}
% \caption{Ablation studies in the Laundry-Loading scenario.}
% \label{fig:abl_study}
% \end{figure*}

\subsection{Ablation Studies}

We conduct ablation studies in the Laundry-Loading scenario with three variants: (i) single-layer graph, which replaces the hierarchical memory with a flat object graph; (ii) image buffer, which stores historical images instead of graph memory; and (iii) w/o state annotation, which disables the risk predictor’s semantic-state annotations while retaining the hierarchical graph. Fig. 7 compares these variants with the complete framework using the metrics in Eq. \eqref{eq2}.

The complete framework achieves the highest $SR_L$ and $SSR_L$ and the lowest $Vio$. The single-layer graph plateaus early in task completion, while the image buffer incurs the highest violation rate, supporting the benefits of hierarchical structure and explicit relational memory for using historical context. Removing the state annotation increases the final $Vio$ from 0.11 to 0.20, whereas $SSR_L$ decreases slightly. This discrepancy arises because the additional violations are strongly coupled with task failures. Unsuccessful executions contribute zero to $SSR_L$ regardless of whether violations occur, while unsafe failures still increase ($Vio$). Thus, the small ($SSR_L$) difference masks a substantial safety benefit of state annotation, particularly during unsuccessful executions.

% 对比的变体：single-layer graph, image buffer, w/o state annotation
% 结果基本合理，需要补充分析。w/o state annotation的vio比ours大很多，但是ssr只是小一点，也是因为vio=1和sr=0的情况强耦合。

% \begin{figure*}[htbp]
% \centering
% \includegraphics[width=0.95\linewidth]{figs/scene6_knife_ablation.pdf}
% \caption{Ablation studies in the Laundry-Loading scenario.}
% \label{fig:abl_study}
% \end{figure*}

\subsection{Latency Analysis}
Table~\ref{tab:latency} reports the average token usage and inference latency per planning step, measured on the real-robot kitchen task environment. Compared to the base VLM planner, our method incurs higher token consumption due to the additional lifelong memory and risk reasoning modules. Nevertheless, the proposed subgraph retrieval mechanism substantially mitigates this overhead: by supplying the LLM with only a semantically relevant local subgraph rather than the full memory, it reduces both token usage and latency. These results demonstrate that the hierarchical graph memory offers a favorable balance between contextual richness and computational efficiency, yielding a tractable cost for real-world deployment.

\begin{table}[htbp]
\centering
\caption{Average token usage and latency per planning step.}
\label{tab:latency}
\begin{tabular}{lcc}
\toprule
Method & Avg. Tokens & Avg. Latency (s) \\
\midrule
Base VLM Planner & 5662.0 & 6.9 \\
Ours w/o subgraph retrieval & 15225.3 & 12.9 \\
Ours & 14940.9 & 11.9 \\
\bottomrule
\end{tabular}
\end{table}

\section{Conclusion}
This paper presents a spatially grounded lifelong memory framework, SafeHive, for safe task planning of embodied agents. Unlike existing approaches that rely on instantaneous safety reasoning from current observations, our framework enables persistent safety awareness by continuously accumulating and organizing environmental knowledge across lifelong interactions. Specifically, we introduce a hierarchical graph memory that integrates spatially grounded coarse-grained landmarks with fine-grained objects, allowing embodied agents to maintain structured and scalable memory representations in lifelong environments. Based on this hierarchical memory, we further develop an iterative retrieval-and-reasoning mechanism that efficiently identifies action-relevant subgraphs for risk prediction, avoiding exhaustive reasoning over the growing lifelong memory. The predicted risks and explanations are incorporated into the VLM-driven planner to enable proactive replanning before executing potentially unsafe actions. Experiments in simulation and on real robots demonstrate improved task success and safe success with fewer safety violations across sequential tasks. Ablation studies confirm the contributions of hierarchical memory and state annotations, while subgraph retrieval reduces token usage and inference latency compared with full-graph reasoning.

% Extensive experiments in both simulated benchmarks and real-world robotic environments demonstrate that the proposed framework significantly improves lifelong safe task completion while maintaining efficient reasoning.

Future work can explore several promising directions. First, although this work focuses on safety-aware task planning, the proposed hierarchical memory provides a general representation for organizing lifelong embodied knowledge and can potentially benefit broader applications, such as environment exploration and knowledge transfer across tasks. Second, current memory construction relies on predefined object categories and spatial relationships. Extending the framework toward open-vocabulary and automatically evolving memory structures would further enhance its scalability in unconstrained environments. Finally, integrating hierarchical memory with embodied foundation models, such as vision-language-action models, may enable more adaptive and generalizable lifelong learning capabilities for future embodied agents.

\section*{Acknowledgments}
% This should be a simple paragraph before the References to thank those individuals and institutions who have supported your work on this article.
This work is supported by the National Natural Science Foundation of China (62306088) and the Natural Science Foundation of Heilongjiang Province (YQ2024F007). Generative AI tools were used to assist with language refinement. All scientific content, methodology,
experimental results, and conclusions were developed and verified by the authors.

\bibliographystyle{IEEEtran}
\bibliography{refer}

\end{document}